\documentclass[11pt]{article}

\usepackage[margin=1in]{geometry}
\usepackage{amsmath,amssymb,amsfonts}
\usepackage{graphicx}
\usepackage{booktabs}
\usepackage{multirow}
\usepackage{microtype}
\usepackage{xcolor}
\usepackage{hyperref}
\usepackage[numbers,sort&compress]{natbib}
\usepackage{caption}
\usepackage{listings}

\hypersetup{
  colorlinks=true,
  linkcolor=blue!60!black,
  citecolor=blue!60!black,
  urlcolor=blue!60!black
}

\title{\textbf{Universal Neuralese: Cross-Family KV-Cache Communication for Multi-Agent LLM Swarms}}

\author{
  Ayan Bandyopadhyay \\
  finic.ai \\
  \texttt{https://github.com/Ayan-Bandyopadhyay/neuralese-swarms}
}

\date{}

\begin{document}
\maketitle

\begin{abstract}
In multi-agent LLM systems, workers usually communicate with the coordinator in English, which then needs to be decoded token by token.
Direct internal state transfer avoids the decoding process but it is unclear how much information can be transferred between models of different families.
We demonstrate that frozen models from three families can send messages to a fourth via its KV cache without producing any output words, with accuracy within a point of English summaries on 8-way code routing tasks.
To achieve that, we train one translator for a single sender and add additional senders using closed-form orthogonal Procrustes rotation per layer without any gradient-based training.
We discovered that KV handoff is 16.6 to 19.4 times faster than generating English summaries under a matched coordinator protocol.
The pure KV-swarm does not perform as well as English on a more difficult version of the problem where all identifiers are stripped.
We discovered that our \emph{Words-Before-KV} (WBK) technique, which sends 16 words copied from the input ahead of a scaled KV cache, significantly outperforms English on this harder task (85.60\% vs 77.04\%) at 15.9 times lower latency.
WBK also outperforms 16 copied words without KV on a strictly untouched 717-problem replication set.
However, the KV cache does not provide statistically significant improvements over 16 copied words on Wikipedia retrieval, code generation and math word problems.
Our findings suggest that, at least at 1B--1.7B scale, cross-family KV transfer is quite good for routing and adds to copied words on stripped code, but loses too many details for effective retrieval and synthesis.
\end{abstract}

\section{Introduction}
When several LLM workers each handle their own documents, they almost always report back to the coordinating agent in English.
The costs of this setup are lopsided.
A worker can read a whole document in one parallel pass, but it has to write the summary one token at a time.
In a protocol-matched run using one A100 GPU, it takes 2.87--3.23 seconds for eight workers to write English summaries and have them scored per document, while passing KV caches directly needs just 0.17 seconds.

What we pass to the receiving model is a KV cache: the keys and values a transformer computes at each layer for the tokens it has already seen.
As recently shown in Cache-to-Cache (C2C) communication~\citep{fu2025c2c}, one frozen LLM is able to directly write to the KV cache of another LLM without producing any intermediate text.
The disadvantage of C2C is that it has to learn a separate translator for each pair of sender and receiver, so $N$ model families need $O(N^2)$ translators, and adding a new sender requires another round of backpropagation through the receiver.
Several recent methods also move KV caches between different model families, either with a trained mapper per pair of models~\citep{alabdulkareem2026swat,lee2026mot,chen2026dense} or with closed-form maps fitted in KV space~\citep{heo2026closedform,chu2026kvport,yun2026heterofold}; we compare with them in Section~\ref{sec:related}.
On the other hand, the Platonic Representation Hypothesis~\citep{huh2024platonic} and Plato's Key~\citep{cheng2026platoskey} suggest that the independently trained models tend to develop similar internal geometry.
If the geometry is similar enough that an orthogonal Procrustes rotation~\citep{schonemann1966procrustes} (a rigid rotation of one set of vectors onto another) can align the hidden states in closed form, the two ideas can be combined.

This is the approach that we adopt in this work.
Specifically, we train a single translator from one sender (\texttt{SmolLM2-1.7B}) to the KV cache of a frozen receiver (\texttt{Qwen2.5-1.5B}, with $K=64$ slots), and then connect two additional frozen senders (\texttt{TinyLlama-1.1B} and \texttt{OLMo-2-1B}) to that translator via per-layer orthogonal Procrustes rotation $R_\ell \in O(2048)$.
Fitting those rotations takes about 65 seconds for 4,000 unlabeled texts and does not require any gradient descent.
Our shared 28-layer RoPE-aligned KV space is called \emph{Universal Neuralese}.
The translator design is inspired by C2C, and the rotation is based on Plato's Key.
Our main goal is to use the rotation to connect more senders to an existing translator in closed form, without retraining, and to test where that works and where it breaks down.

On standard code routing, it performs well.
For example, on the 8-way task where the coordinator needs to identify which worker's file answers a given prompt (\texttt{MBPP-8 Standard}), a mixed swarm of all three types of senders achieved 93.39\%, which is close to the 94.16\% of 128-token English summaries (English-128); the marginal 95\% confidence intervals overlap.
In our protocol-matched single-GPU timing runs on \texttt{SmolLM2}$\to$\texttt{Qwen2.5}, the KV handoff was 16.6 and 19.4 times faster than English-128 on Standard (172.6\,ms vs 2,865.4\,ms) and Stripped (166.7\,ms vs 3,231.0\,ms), respectively; we did not time the mixed-family swarm on its own, and we did not run an ablation that removes RoPE alignment (Section~\ref{sec:limits}).

When the identifiers are removed from the code, so that surface names cannot be matched anymore, the weaknesses become apparent.
The mixed rotated swarm falls to 59.53\%, well behind English summaries at 69.65\%.
When we compare the effect of plain rotation with generalized Procrustes analysis, Ridge regression, and two to three-minute MLP distillation, we can see that the plain rotation is sufficient for standard routing and \texttt{HotpotQA} transfer, while short distillation manages to recover 3 to 9 points on stripped code.
We also experiment with varying slot budget, Wikipedia retrieval (\texttt{HotpotQA-10Doc}), and unrestricted code generation from the cache alone (\texttt{MBPP pass@1}).
In the more difficult cases, the translator can get the general idea of what needs to be done, but it still lags far behind English, although combining caches of two workers helps somewhat (6/100 vs.\ 0/100 when a cache from the wrong task is provided).

What closes the gap on stripped routing, and then reverses it, is a simple hybrid message called \emph{Words-Before-KV} (WBK).
Each worker takes up to 16 of the highest-surprisal words from its input and puts them before its value-scaled KV cache ($v=0.5$) without any additional training.
\emph{Words-Before-KV} obtains 83.66\% to 85.60\% across the three senders on the sanitized \texttt{MBPP-8 Stripped} split ($n=257$); gains of the hybrid above the copied words alone are 4.3 to 5.1 percentage points ($p=0.060$ to $0.090$).
In a paired comparison on \texttt{SmolLM2}, \emph{Words-Before-KV} even beats the English-128 (85.60\% vs.\ 77.04\%, $+8.56$ points, $p=0.0062$) at 15.9 times lower latency, while the 16 copied words alone are $+4.28$ points over English ($p=0.215$).
To find out whether the cache really helps when $v=0.5$ is fixed beforehand, the experiment was repeated with 717 completely pristine MBPP problems; the hybrid obtained 82.85\%, while the 16 copied words alone obtained 69.74\% ($+13.11$ points, exact McNemar test~\citep{mcnemar1947note}, $p<10^{-6}$).
This advantage does not hold everywhere, however.
On \texttt{HotpotQA-10Doc}, full \texttt{MBPP} generation, \texttt{HumanEval}, and \texttt{GSM8K}, \emph{Words-Before-KV} shows no statistically significant gains over copied words alone, the cache from the wrong task explains most of the gain in code generation, and further fine-tuning (800 steps) makes generation worse.

Together, the findings say something about both multi-agent systems and representation alignment.
At 1B--1.7B parameters, a KV handoff can replace English summaries when the coordinator only needs to route documents, and every latent communication method should be compared against a baseline of a few copied words.
On the representation side, it is promising that a rigid layer-by-layer rotation transfers task signal across three frozen families, whereas the retrieval and generation failures show how much detail is lost once a document is compressed into 64 pooled vectors.

\section{Method}
\label{sec:method}

The swarm has one frozen coordinator $\mathcal{M}_{\text{recv}}$ (\texttt{Qwen2.5-1.5B-Instruct}) with $L_{\text{dst}}=28$ layers and $H_{\text{kv}}=2$ KV heads of dimension $d_h=128$, so each key or value is 256-dimensional.
The swarm also has three frozen workers $\{\mathcal{M}_1, \dots, \mathcal{M}_N\}$ from various model families, all with the same $d=2048$ hidden width (Table~\ref{tab:models}).

\begin{table}[t]
\centering
\small
\caption{All four 100\% frozen LLM families evaluated in our swarm. Every family has a distinct layer depth and tokenizer (\texttt{SmolLM2} and \texttt{TinyLlama} both use Llama-style blocks).}
\label{tab:models}
\resizebox{\linewidth}{!}{%
\begin{tabular}{llcccl}
\toprule
Role & Model & Layers & Hidden $d$ & Tokenizer & Alignment to Hub \\
\midrule
Anchor Worker & \texttt{SmolLM2-1.7B-Instruct}~\citep{allal2025smollm2} & 24 & 2048 & HF BPE & Anchor translator (18.5M) \\
Worker 2 & \texttt{TinyLlama-1.1B-Chat-v1.0}~\citep{zhang2024tinyllama} & 22 & 2048 & SentencePiece & Pure Procrustes (0 train) / MLP \\
Worker 3 & \texttt{OLMo-2-0425-1B-Instruct}~\citep{olmo2024olmo2} & 16 & 2048 & OLMo-2 BPE & Pure Procrustes (0 train) / MLP \\
Coordinator & \texttt{Qwen2.5-1.5B-Instruct}~\citep{qwen2024qwen25} & 28 & 1536 & Qwen BPE & 100\% Frozen Receiver \\
\bottomrule
\end{tabular}}
\end{table}

\subsection{Anchor KV translator}
Every message should be the same size whatever the length of the document, so we compress the sender's hidden states before translating them.
A document $x$ of $T$ tokens goes through frozen \texttt{SmolLM2-1.7B} ($\mathcal{M}_1$) once, giving hidden states $H^{(1)} \in \mathbb{R}^{L_{\text{src}} \times T \times d}$.
Each layer is average-pooled down to $K$ memory slots with \texttt{AdaptiveAvgPool1d}$(K)$, and we get $Z^{(1)} \in \mathbb{R}^{L_{\text{src}} \times K \times d}$.

{\sloppy
A small translator $f_\theta$ (\texttt{CrossFamilyKVTranslator}, $18.49$ million parameters) turns $Z^{(1)}$ into keys and values for the receiver, $\{(\tilde{K}_\ell, V_\ell)\}_{\ell=1}^{L_{\text{dst}}}$, where $\tilde{K}_\ell, V_\ell \in \mathbb{R}^{H_{\text{kv}} \times K \times d_h}$; at this point, there is no position encoding for the keys.
Receiver layer $j$ (zero-based counting) reads one layer of the source, $\lfloor j L_{\text{src}} / L_{\text{dst}} \rfloor$.
After LayerNorm and a GELU MLP ($2048 \to 256 \to 512$), it is divided into 256-dimensional key and value, normalized, reshaped to $H_{\text{kv}}=2$ heads, $d_h=128$, and multiplied by learned per-layer key and value scales.
\par}

\paragraph{Global RoPE positioning.}
The keys for \texttt{Qwen2.5} are stored after going through rotary position encoding (RoPE)~\citep{su2024roformer}.
Therefore, if we put our translated keys directly into the cache, they would not be in the correct positions relative to each other.
We rotate each key to its destination cache location $p \in [p_0, p_0 + K - 1]$ using the frozen rotary module of $\mathcal{M}_{\text{recv}}$ before writing it into the \texttt{DynamicCache}:
\begin{equation}
  K_\ell[:, k, :] = \mathrm{RoPE}_{\text{recv}}\!\left(\tilde{K}_\ell[:, k, :],\; p_0 + k\right), \quad k \in \{0, \dots, K-1\}.
\end{equation}
For a single document, $p_0 = 0$, so the receiver's query tokens begin at position $K$.
When the caches of two workers are combined, Worker~1 uses positions from $0$ to $K-1$ and Worker~2 uses positions from $K$ to $2K-1$; the two are joined along the sequence and the query begins at position $2K$.

\paragraph{Continuation pretraining.}
$f_\theta$ is trained so that the frozen $\mathcal{M}_{\text{recv}}$ predicts the text that follows, given only the translated cache.
The loss function is defined as next-token cross-entropy of continuation pairs $(x_{\text{prefix}}, x_{\text{cont}})$.
Up to 16,000 continuation pairs (where the continuation is a natural language description of a chunk of Python code) are selected from the \texttt{python\_\allowbreak code\_\allowbreak instructions\_\allowbreak 18k\_\allowbreak alpaca} dataset and up to 16,000 continuation pairs (where the continuation is the second half of the paragraph) are selected from the \texttt{WikiText-103} dataset~\citep{merity2017pointer}, reserving 120 pairs for validation purposes.
None of the training pairs come from MBPP or HotpotQA, but the code-to-description objective has the same form as the \texttt{MBPP-8} routing score.
Sender inputs are cut to 200 tokens and receiver continuations to 48 tokens.

There are two phases of training for a batch size of 8 on one A100, consisting of 2,500 steps with $K=16$ (20,000 pairs sampled, 648.6 seconds) and then 1,500 steps with $K=64$ from the first-phase checkpoint (12,000 pairs sampled, 386.4 seconds).
The whole training procedure lasts around 17 minutes including validation.
The held-out validation loss decreases from $12.449$ before training to $2.195$ after the first phase and to $2.162$ after the second.
For reference, feeding the receiver a cache from another document leads to a loss of $4.232$ ($2.070$\,nats higher, or $7.9\times$ perplexity higher), while letting \texttt{Qwen2.5} read the truncated text produces $2.387$.

\subsection{Adding new sender families}
With $f_\theta$ fixed, our objective is to enable another set of sender models $\mathcal{M}_m$ (\texttt{TinyLlama} and \texttt{OLMo-2}) to write into the same KV space while not backpropagating through $\mathcal{M}_{\text{recv}}$ or using any labels for the tasks.
We experiment with three different closed-form mappings in addition to a trained one, all fitted on 4,000 unlabeled texts where $d=2048$ is assumed for all senders.

The simplest is an orthogonal Procrustes rotation adapted from Plato's Key~\citep{cheng2026platoskey}, without any centering or scaling.
The layers $\ell \in \{0, \dots, 23\}$ of \texttt{SmolLM2} are aligned with their closest proportionate layers $s(\ell) = \mathrm{round}(\ell \cdot (L_m - 1)/23)$ of $\mathcal{M}_m$.
The pooled hidden states $X_\ell, Y_\ell \in \mathbb{R}^{(4000 K) \times 2048}$ of $\mathcal{M}_m$ and $\mathcal{M}_1$ are stacked, and we solve for the rotation
\begin{equation}
  R_\ell = \arg\min_{R^\top R = I} \|X_\ell R - Y_\ell\|_F = U_\ell V_\ell^\top, \quad \text{where } X_\ell^\top Y_\ell = U_\ell \Sigma_\ell V_\ell^\top.
\end{equation}
At inference time, the rotated states $\hat{Y}_\ell = X_\ell R_\ell$ go directly through the frozen translator $f_\theta$.
Once features are extracted, calculation and verification of all 24 rotations require 64.0--66.1 seconds on the GPU, producing 24 dense $2048 \times 2048$ matrices (approximately $100.7$ million elements, or 384\,MiB of FP32).

Finally, we also consider two relaxed closed-form fitting procedures into the same frozen $f_\theta$: generalized Procrustes analysis, which includes the centering and scaling of input data ($\hat{Y}_\ell = s_\ell (X_\ell - \mu_X) R_\ell + \mu_Y$) and ridge regression on centered data ($W_\ell = (\tilde{X}_\ell^\top \tilde{X}_\ell + \lambda I)^{-1} \tilde{X}_\ell^\top \tilde{Y}_\ell$, with the target mean added back afterwards).
As a trained baseline, KV hub distillation trains a new 18.5M-parameter MLP translator $f_{\phi_m}$ with 900 AdamW~\citep{loshchilov2019adamw} iterations (from 108 to 174 seconds) in order to reproduce the KV outputs of the anchor $(K^{\text{hub}}, V^{\text{hub}})$, with MSE plus a down-weighted cosine loss on the same 4,000 unlabeled texts and no gradients from the receiver.

\subsection{Hybrid words-before-KV messages}
Each worker already computes next-token probabilities in its single pass, so finding the words it found most surprising costs nothing extra.
For each whitespace tokenized word $w$ from the shortened document (256 tokens at most), we sum the negative log likelihoods of the subword tokens that overlap this word $w$, $s(w) = \sum_{t \in w} -\log P_{\text{worker}}(x_t \mid x_{<t})$.
Then we take up to $M$ such words that were the most surprising, keep them in their original order, and send them along with the $K=64$ KV cache.
Sending whole words and not subword IDs avoids tokenizer mismatch between families.

The order of the two channels matters, and so does the scaling of the KV values.
If the translated cache comes first, the copied words attend to its noisy slots as they get encoded.
With our arrangement of \emph{Words-Before-KV}, \texttt{Qwen2.5} encodes \texttt{"Key terms: <M words>\textbackslash n"} first, at positions $p \in [0, P-1]$, so that the text gets a clean cache, and then adds the $K=64$ translated slots for $p \in [P, P+K-1]$ scaled with a value of $v \in (0, 1]$ just before the query or function header.
Unless mentioned otherwise, we use $v=0.5$, which was the result of a sweep over \texttt{MBPP-8 Stripped}.

\section{Experimental Setup}
All the experiments are conducted using an NVIDIA A100-SXM4-40GB GPU.
Frozen models and KV cache exchanges take place in the \texttt{bfloat16} format, while the translator and closed-form fits are done in the FP32 format.
Confidence intervals are 95\% percentile-bootstrap intervals~\citep{efron1979bootstrap} estimated using 2,000 resamples of examples with a fixed seed.
Where we computed bootstrap differences, they are paired.
For \texttt{SmolLM2}, paired comparisons between KV/WBK and \texttt{Eng-128} are given in Section~\ref{sec:hybrid}.
Unpaired comparisons to English are given in Table~\ref{tab:mbpp}.
Small differences in Table~\ref{tab:mbpp} should not be considered statistically significant.

\paragraph{Routing code (\texttt{MBPP-8 Standard} \& \texttt{Stripped}).}
We build an eight-file routing task ($n=257$, chance $=12.5\%$) from the full sanitized \texttt{MBPP} test split~\citep{austin2021mbpp}, with 8 parallel workers.
Each of the workers is provided either with the reference solution or one of the seven distractors selected randomly within the same test split.
Given the prompt, frozen \texttt{Qwen2.5-1.5B} must select the right file, and in the KV and English conditions it does not see the actual code at all.
Because the right file is easy to recognize from function and variable names, we also build \texttt{MBPP-8 Stripped}.
This test variant strips the function and variable names from each of the files using Python's \texttt{ast} library through renaming eligible functions, arguments, and variables into placeholders such as \texttt{def f0(v0):}, while removing the docstrings and annotations.
Built-ins, imports, attributes, and literals are left unchanged, as are files that cannot be parsed.

\paragraph{Wikipedia retrieval (\texttt{HotpotQA-10Doc}).}
Utilizing the \texttt{HotpotQA} distractor validation split~\citep{yang2018hotpotqa}, we take the first 200 questions that have a short answer other than ``yes'' or ``no'' and whose supporting titles appear among the 10 articles (2 supporting articles + 8 distractor articles, Hit@1 $=20\%$ by chance).
We measure Hit@1, meaning the top-ranked article is a supporting one, and Recall@2.

\paragraph{Free-form code generation and two-worker fusion (\texttt{MBPP pass@1}).}
Here the receiver has to write code, not pick among candidate files.
On $n=100$ sanitized MBPP tasks, the worker reads the problem description and one example assertion (with the function renamed to \texttt{f0}) and sends $K=64$ KV slots and no text at all.
With these KV slots and the stripped header \texttt{def f0(v0, ...):} (number of arguments taken from the reference solution), we greedily decode up to 128 tokens using the frozen \texttt{Qwen2.5} model.
We clean out any extra output and run the result in a subprocess with two-second time limit on all rewritten assertions from \texttt{test\_list} including the example assertion of the worker, but not loading \texttt{test\_imports} (\texttt{pass@1}).
When there are two workers, \texttt{SmolLM2} gets only the problem description ($p \in [0, 63]$) and \texttt{TinyLlama} gets only the example assertion ($p \in [64, 127]$).
For this $n=100$ experiment, we use the distilled translators of \texttt{TinyLlama} and \texttt{OLMo-2} and not pure rotations, and the control here is a single \texttt{SmolLM2} cache based on the complete specification of the wrong task.

\paragraph{Baselines and scoring.}
In our retrieval benchmarks, we compare our approaches to two baselines: \texttt{Eng-128}, in which each worker summarizes its document in English using no more than 128 tokens (on average 87 to 128 tokens; the tables refer to it as ``uncapped,'' only because an earlier baseline was capped at 48 tokens), and \texttt{Verbatim}, which provides the full text to the receiver as the upper bound.
All approaches are evaluated using the same scoring function, where frozen \texttt{Qwen2.5-1.5B} selects the document whose message minimizes the negative log probability of the prompt, $\hat{j} = \arg\min_j \mathrm{NLL}(\text{prompt} \mid \text{message}_j)$, after the prompts are truncated to 48 tokens.
This scoring rule turns out to matter a great deal.
When the same RoPE-aligned $K=16$ caches are presented together in one multiple-choice prompt, accuracy is close to chance (12.84\% on Standard and 14.40\% on Stripped), while scoring each candidate document separately gives 93.00\% and 64.59\%.
In addition, we provide a shuffled-KV control for each retrieval benchmark, which swaps caches between candidates to check that accuracy depends on each document getting its own cache.

\section{Results}

\subsection{Code routing across families}
\begin{figure}[t]
  \centering
  \includegraphics[width=\linewidth]{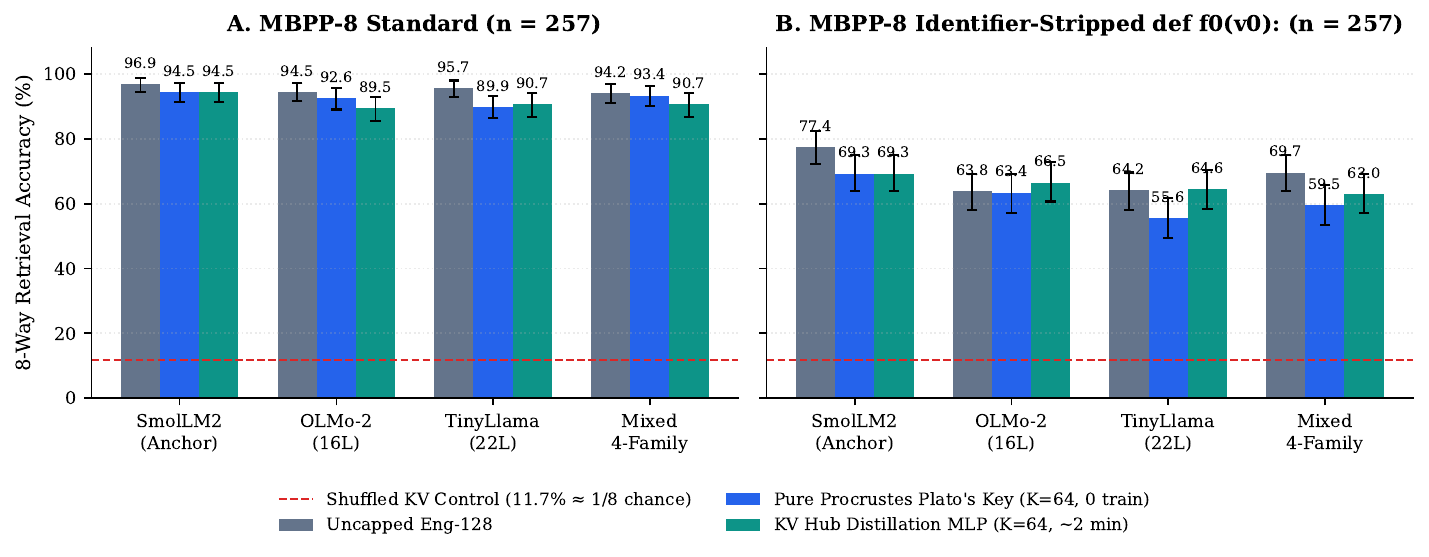}
  \caption{Zero-shot 8-way code routing accuracy (\texttt{MBPP-8}, $n=257$, 95\% bootstrap CIs) across all four frozen LLM families at $K=64$. Pure closed-form Orthogonal Procrustes (blue, no gradient training) is close to Uncapped \texttt{Eng-128} (gray) on Standard, but trails it for \texttt{TinyLlama} and the mixed swarm on Stripped; optional 2--3-minute MLP hub distillation (teal) scores close to \texttt{Eng-128} for \texttt{OLMo-2} and \texttt{TinyLlama} on Stripped code. For \texttt{SmolLM2}, both colored bars show the same pretrained anchor translator.}
  \label{fig:mbpp}
\end{figure}

At $K=64$, a rigid rotation is all that new frozen families need to match English on standard code routing, while on stripped code both English summaries and a trained translator do better than pure rotations (see Figure~\ref{fig:mbpp}, Table~\ref{tab:mbpp}).

When \texttt{OLMo-2-1B} is rotated into \texttt{SmolLM2}'s frozen translator through orthogonal matrices $R_\ell \in O(2048)$, it scores 92.61\% on \texttt{MBPP-8 Standard}, ahead of the trained 18.5M parameter MLP at 89.49\%, but the two marginal 95\% CIs overlap.
On \texttt{MBPP-8 Stripped}, rotated \texttt{OLMo-2-1B} scores 63.42\% while \texttt{OLMo-2} itself scores 63.81\% on its English summaries.

A mixed swarm of 8 workers drawn from \texttt{SmolLM2}, \texttt{TinyLlama} (rotated), and \texttt{OLMo-2} (rotated) reaches 93.39\% on \texttt{MBPP-8 Standard}, against 94.16\% for English summaries and 90.66\% for the mixed distilled swarm.
However, in \texttt{MBPP-8 Stripped}, we have different results: the mixed rotated swarm gets 59.53\%, while \texttt{Eng-128} gets 69.65\%.

Whether a rigid rotation outperforms a more flexible linear map depends on the sender.
Indeed, with \texttt{OLMo-2}, a rigid rotation (92.61\% Standard, 63.42\% Stripped) outperforms generalized Procrustes (85.60\%, 57.59\%) and Ridge regression (85.21\%, 56.42\%), even though the latter aligns closer to hidden states of the anchor model on the held-out split (cosine similarity 0.792 vs.\ 0.646).
We suspect that, because it preserves norms and angles, the rigid rotation keeps the states closer to what \texttt{SmolLM2}'s translator was trained on, although we did not test this.
For \texttt{TinyLlama} the order is reversed: Ridge regression slightly outperforms the rigid rotation on both splits (90.66\% and 58.37\% vs.\ 89.88\% and 55.64\%).

Distillation helps most on stripped code.
Two or three minutes of distillation make \texttt{OLMo-2} better than the plain rotation by 3.1 points (from 63.42\% to 66.54\%), and \texttt{TinyLlama} is 9.0 points better after distillation (from 55.64\% to 64.59\%).
Thus, both models are slightly above their corresponding English summaries (63.81\% and 64.20\%), by seven tasks and one task out of 257 tasks respectively.

\begin{table}[t]
\centering
\small
\caption{Zero-shot \texttt{MBPP-8} ($n=257$, 8-way, chance $12.5\%$) comparing Uncapped \texttt{Eng-128}, Pure Orthogonal Procrustes (no gradient training), Closed-Form Ridge, and KV Hub Distillation (18.5M MLP) at $K=64$. ``Mixed 4-Family Swarm'' denotes three sender families plus the \texttt{Qwen2.5} coordinator. In protocol-matched timing runs on \texttt{SmolLM2}$\to$\texttt{Qwen2.5} (Section~\ref{sec:hybrid}), the 8-worker handoff takes \textbf{166.7--172.6\,ms} for $K=64$ Neuralese vs.\ \textbf{2,865.4--3,231.0\,ms} for \texttt{Eng-128}.}
\label{tab:mbpp}
\resizebox{\linewidth}{!}{%
\begin{tabular}{llcc}
\toprule
Worker Family $\to$ Frozen \texttt{Qwen2.5-1.5B} & Method & \texttt{MBPP-8 Standard} & \texttt{MBPP-8 Stripped} \\
\midrule
\multirow{2}{*}{\texttt{SmolLM2-1.7B} (24L Anchor)} & Uncapped \texttt{Eng-128} & 96.89\% [94.6, 98.8] & 77.43\% [72.4, 82.5] \\
 & Anchor $K=64$ KV Neuralese & \textbf{94.55\%} [91.4, 97.3] & \textbf{69.26\%} [63.8, 75.1]\textsuperscript{\dag} \\
\midrule
\multirow{4}{*}{\texttt{OLMo-2-1B} (16L, 0-shot)} & Uncapped \texttt{Eng-128} & 94.55\% [91.8, 97.3] & 63.81\% [58.0, 69.3] \\
 & \textbf{Pure Procrustes} (64\,s fit+val, 0 train) & \textbf{92.61\%} [89.1, 95.7] & 63.42\% [57.2, 69.3] \\
 & Closed-Form Ridge (0 train) & 85.21\% [80.9, 89.5] & 56.42\% [50.6, 62.7] \\
 & KV Hub Distillation MLP (108s) & 89.49\% [85.6, 93.0] & \textbf{66.54\%} [60.7, 72.8] \\
\midrule
\multirow{4}{*}{\texttt{TinyLlama-1.1B} (22L, 0-shot)} & Uncapped \texttt{Eng-128} & 95.72\% [93.0, 98.1] & 64.20\% [58.0, 69.7] \\
 & \textbf{Pure Procrustes} (66\,s fit+val, 0 train) & 89.88\% [86.4, 93.4] & 55.64\% [49.4, 61.9] \\
 & Closed-Form Ridge (0 train) & 90.66\% [86.8, 94.2] & 58.37\% [52.5, 64.6] \\
 & KV Hub Distillation MLP (174s) & \textbf{90.66\%} [86.8, 94.2] & \textbf{64.59\%} [58.4, 70.4] \\
\midrule
\multirow{3}{*}{\textbf{Mixed 4-Family Swarm}} & Uncapped \texttt{Eng-128} & 94.16\% [91.1, 96.9] & 69.65\% [63.8, 75.1] \\
 & \textbf{Pure Procrustes Swarm} (0 train) & \textbf{93.39\%} [90.3, 96.5] & 59.53\% [53.3, 65.8] \\
 & KV Hub Distillation Swarm & 90.66\% [86.8, 94.2] & \textbf{63.04\%} [57.2, 69.3] \\
\midrule
\textit{Controls} & Shuffled KV / Verbatim Ceiling & 11.67\% / 98.83\% & 11.67\% / 92.61\% \\
\bottomrule
\multicolumn{4}{l}{\footnotesize \textsuperscript{\dag}In the standalone $K=64$ scaling run (\texttt{kv\_k64\_all.json}), \texttt{SmolLM2} Stripped reached 70.82\% [65.4, 76.7] (166.0\,ms).}
\end{tabular}}
\end{table}

\subsection{Slot count and latency}
\begin{figure}[t]
  \centering
  \includegraphics[width=\linewidth]{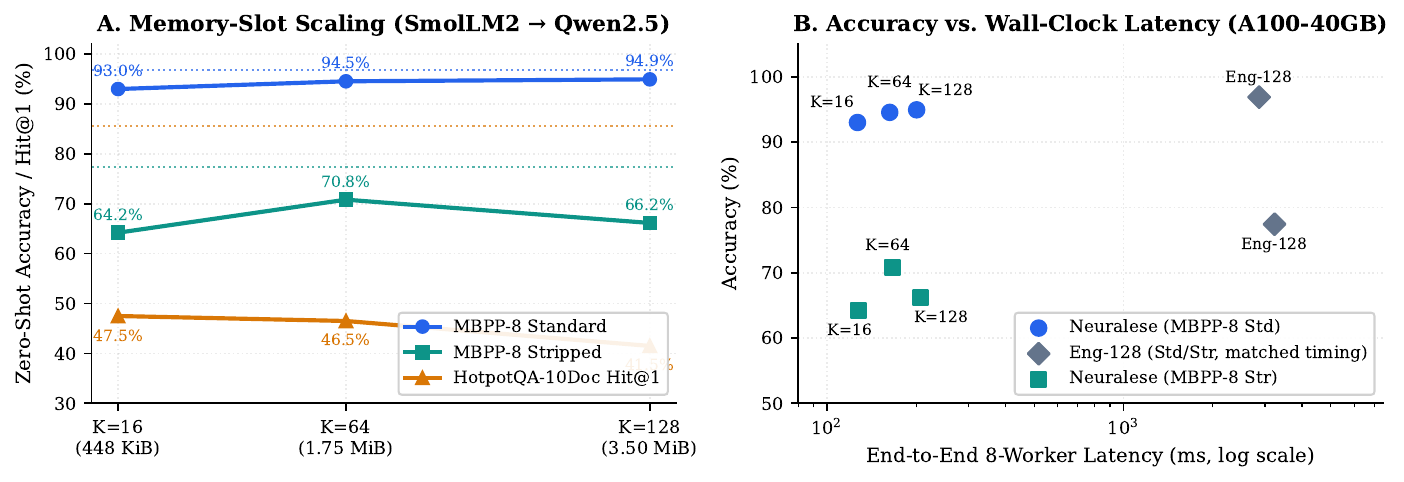}
  \caption{\textbf{A.} Memory-slot scaling ($K=16 \to 64 \to 128$) on \texttt{SmolLM2}$\to$\texttt{Qwen2.5}; dotted lines show \texttt{Eng-128}. Stripped accuracy peaks at $K=64$ while HotpotQA does not improve with $K$. \textbf{B.} Accuracy vs.\ 8-worker latency (log scale, A100-40GB). The KV latencies are from the slot-scaling runs. The \texttt{Eng-128} latencies are from the protocol-matched timing run (2,865.4\,ms Standard, 3,231.0\,ms Stripped; Section~\ref{sec:hybrid}), with accuracies from the likelihood-scoring runs.}
  \label{fig:scaling}
\end{figure}

Going from 16 to 64 slots improves stripped code routing by 6.6 points; however, a further increase to 128 slots hurts both stripped code routing and Wikipedia retrieval (Figure~\ref{fig:scaling}, Table~\ref{tab:scaling}).
Each KV slot takes $28 \times 2 \times 256 \times 2 = 28{,}672\text{\,B}$ ($28\text{\,KiB}$) in \texttt{bfloat16}.
From $K=16$ to $K=64$ on \texttt{SmolLM2}$\to$\texttt{Qwen2.5}, \texttt{MBPP-8 Stripped} increases from 64.20\% to 70.82\%; 8-worker latency goes from 126.8\,ms (Standard) and 127.5\,ms (Stripped) to 162.9\,ms and 166.0\,ms.

{\sloppy
At $K=128$, Standard accuracy goes up to 94.94\%, while stripped-code accuracy decreases to 66.15\%, and the \texttt{HotpotQA} Hit@1 drops to 41.50\%.
Many MBPP files have fewer than 128 tokens, so \texttt{AdaptiveAvgPool1d}$(128)$ stretches them and repeats neighboring tokens across RoPE positions; we did not test whether this explains the drop.
There is an additional factor, however: checkpoints for larger $K$ values were trained further, starting from the previous checkpoint, so training budget and the number of slots increase together, and we cannot claim that $K$ causes these differences by itself, including the flat-to-falling \texttt{HotpotQA} numbers in Table~\ref{tab:scaling}.
\par}

\begin{table}[t]
\centering
\small
\caption{Memory-slot scaling (\texttt{SmolLM2-1.7B} $\to$ frozen \texttt{Qwen2.5-1.5B}) vs.\ Uncapped \texttt{Eng-128}. KV latencies are from the slot-scaling runs on \texttt{MBPP-8 Standard}; the \texttt{Eng-128} latency is from the protocol-matched timing run on Standard, where the KV handoff at $K=64$ took 172.6\,ms, a 16.6$\times$ speedup (Section~\ref{sec:hybrid}). $K=16$ accuracies are from the multi-family $K=16$ run; the standalone timed $K=16$ run scored 93.00\% / 64.59\% (126.8 / 127.5\,ms).}
\label{tab:scaling}
\begin{tabular}{lccccc}
\toprule
Method & Payload / Doc & \texttt{MBPP-8 Std} & \texttt{MBPP-8 Str} & \texttt{HotpotQA} Hit@1 & Latency (\texttt{MBPP-8}) \\
\midrule
$K=16$ RoPE KV & 448\,KiB & 93.00\% & 64.20\% & \textbf{47.50\%} & \textbf{126.8\,ms} \\
$K=64$ RoPE KV & 1.75\,MiB & 94.55\% & \textbf{70.82\%} & 46.50\% & 162.9\,ms \\
$K=128$ RoPE KV & 3.50\,MiB & \textbf{94.94\%} & 66.15\% & 41.50\% & 200.7\,ms \\
Uncapped \texttt{Eng-128} & 358\,B & 96.89\% & 77.43\% & 85.50\% & 2,865.4\,ms \\
\bottomrule
\end{tabular}
\end{table}

\subsection{Wikipedia retrieval}
\begin{figure}[t]
  \centering
  \includegraphics[width=\linewidth]{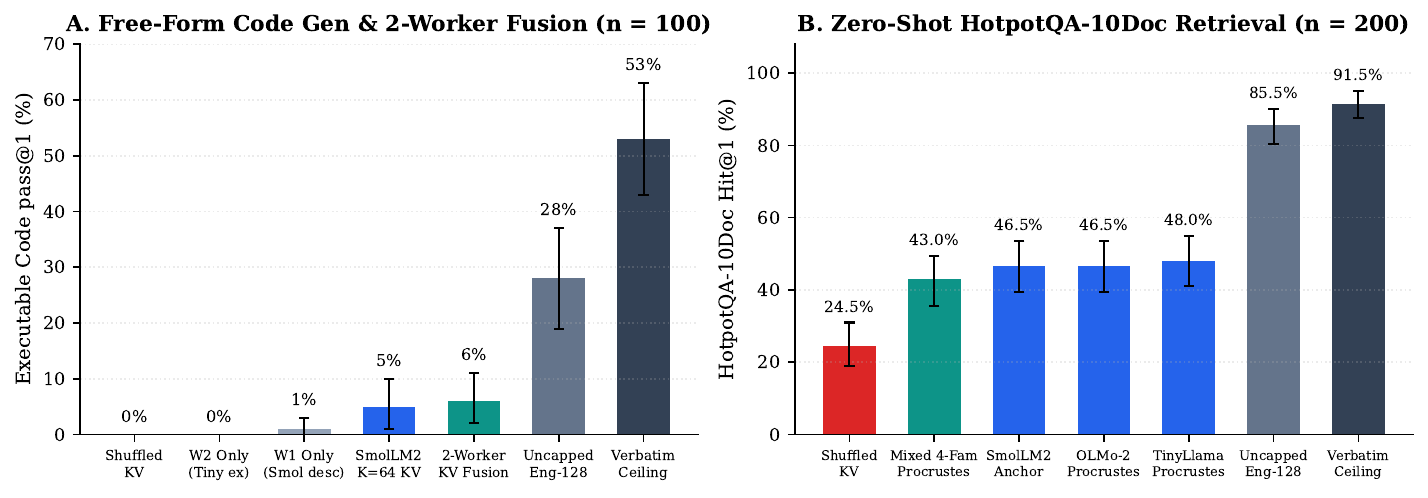}
  \caption{\textbf{A.} True free-form executable code generation (\texttt{MBPP pass@1}, $n=100$, stripped \texttt{def f0(...)}) and 2-worker cross-family KV fusion (\texttt{SmolLM2} desc + \texttt{TinyLlama} example). \textbf{B.} Zero-shot \texttt{HotpotQA-10Doc} multi-family Procrustes transfer ($n=200$).}
  \label{fig:gen_hp}
\end{figure}

For Wikipedia-based retrieval (\texttt{HotpotQA-10Doc}, $n=200$), the rotation generalizes to different model families, while all KV-only approaches lag behind English by wide margins (Figure~\ref{fig:gen_hp}B, Table~\ref{tab:hotpot}).
The rotated \texttt{TinyLlama} model attains a Hit@1 score of 48.00\% and the rotated \texttt{OLMo-2} scores a Hit@1 of 46.50\%, both being within 1.5 percentage points from the \texttt{SmolLM2} anchor that gets 46.50\%.
The swarm that mixes the three sender families yields a Hit@1 score of 43.00\%, far ahead of the shuffled control that has 24.50\%.
On a stand-alone timing experiment on the anchor model, the 10-document KV transfer takes 199.3\,ms against an estimate of 3,948.5\,ms for \texttt{Eng-128} (measured worker decoding time + a fixed 45\,ms allowance for the coordinator); we did not time the rotated senders separately.

The Hit@1 rate of English summaries (85.50\%) is still almost 40 points higher than any KV-only approach.
It seems that pooling blurs the few rare entity names that connect the question with its article, but the current design does not identify what information gets lost.

\begin{table}[t]
\centering
\small
\caption{Zero-shot \texttt{HotpotQA-10Doc} ($n=200$, $K=64$ Pure Procrustes) vs.\ Uncapped \texttt{Eng-128}.}
\label{tab:hotpot}
\begin{tabular}{lccc}
\toprule
Method (\texttt{HotpotQA-10Doc}, $n=200$) & Hit@1 & Recall@2 & Latency (10 docs) \\
\midrule
\texttt{SmolLM2-1.7B} Anchor ($K=64$) & 46.50\% [39.5, 53.5] & 38.75\% [34.3, 43.3] & \textbf{199.3\,ms}\textsuperscript{\ddag} \\
\texttt{TinyLlama-1.1B} Pure Procrustes (0 train) & \textbf{48.00\%} [41.0, 55.0] & \textbf{42.00\%} [37.3, 46.8] & --- \\
\texttt{OLMo-2-1B} Pure Procrustes (0 train) & 46.50\% [39.5, 53.5] & 38.50\% [33.8, 43.5] & --- \\
Mixed 4-Family Procrustes Swarm & 43.00\% [35.5, 49.5] & 34.25\% [29.8, 38.5] & --- \\
\midrule
Uncapped \texttt{Eng-128} (avg 88.8 tok) & \textbf{85.50\%} [80.5, 90.0] & \textbf{68.75\%} [64.5, 73.0] & 3,948.5\,ms\textsuperscript{\ddag} \\
\textit{Shuffled KV / Verbatim Ceiling} & 24.50\% / 91.50\% & 22.25\% / 72.25\% & --- \\
\bottomrule
\multicolumn{4}{p{0.95\linewidth}}{\footnotesize \textsuperscript{\ddag}Anchor timing from the standalone $K=64$ run; \texttt{Eng-128} time includes a fixed 45\,ms coordinator allowance. Other rows were not timed.}
\end{tabular}
\end{table}

\subsection{Code generation and two-worker fusion}
Creating runnable code from a KV cache is much more challenging than routing (\texttt{MBPP pass@1}, $n=100$, stripped \texttt{def f0(...)}; Figure~\ref{fig:gen_hp}A, Table~\ref{tab:gen}).
With $K=64$, one worker of \texttt{SmolLM2} completes 5 out of 100 tasks, while a cache from the incorrect task completes no task.
When \texttt{SmolLM2} receives the task prompt and \texttt{TinyLlama} receives the example assertion, the fused cache solves 6 out of 100 tasks.
On its own, each worker solves 1 or 0 tasks, so the gains from fusion are 5 points [0, 11] and 6 points [2, 11].
English summaries solve 28 tasks, and raw specifications solve 53 tasks; distilled \texttt{TinyLlama} and \texttt{OLMo-2}, each given the full specification alone, solve 0 and 1 tasks, respectively.

Three failures are illustrated in Listing~\ref{lst:qual}.
Even without any text, \texttt{Qwen2.5} can figure out the general topic of the solution -- for example, the length of the month, construction of the largest number from digits, or manipulation of characters within a string -- but the exact logic is off and the code fails the unit tests.

\begin{table}[t]
\centering
\small
\caption{True free-form executable code generation (\texttt{MBPP pass@1}, $n=100$, stripped \texttt{def f0(...)}) and 2-worker cross-family KV fusion.}
\label{tab:gen}
\begin{tabular}{lccc}
\toprule
Mode ($n=100$, Stripped \texttt{def f0(...)}) & \texttt{pass@1} & 95\% CI & Worker Time / Doc\textsuperscript{\S} \\
\midrule
Wrong-task \texttt{SmolLM2} cache (control) & 0.00\% & [0.0, 0.0] & --- \\
Worker 2 Alone (\texttt{TinyLlama} example only) & 0.00\% & [0.0, 0.0] & --- \\
Worker 1 Alone (\texttt{SmolLM2} description only) & 1.00\% & [0.0, 3.0] & --- \\
\texttt{SmolLM2} $K=64$ Neuralese (full spec, 0 words) & \textbf{5.00\%} & [1.0, 10.0] & \textbf{21.2\,ms} \\
\textbf{2-Worker KV Fusion (\texttt{SmolLM2} + \texttt{TinyLlama})} & \textbf{6.00\%} & [2.0, 11.0] & --- \\
\midrule
Uncapped \texttt{Eng-128} (\texttt{SmolLM2} $\to$ \texttt{Qwen2.5}) & \textbf{28.00\%} & [19.0, 37.0] & 3,113.5\,ms \\
\textit{Verbatim Raw Spec Ceiling} & \textit{53.00\%} & [43.0, 63.0] & --- \\
\bottomrule
\multicolumn{4}{p{0.95\linewidth}}{\footnotesize \textsuperscript{\S}Full-spec worker time only (batched KV encoding vs.\ autoregressive summary decoding); receiver generation ($\sim$2--3\,s) is excluded.}\\
\multicolumn{4}{p{0.95\linewidth}}{\footnotesize Bootstrap CIs are degenerate at 0/100; the exact binomial 95\% upper bound is 3.6\%.}
\end{tabular}
\end{table}

\begin{figure}[t]
\begin{lstlisting}[caption={Abridged and reformatted failing generations from frozen \texttt{Qwen2.5-1.5B} conditioned only on 0-word cross-family KV vectors + stripped header \texttt{def f0(...)} (docstrings lightly paraphrased). The semantic topic transfers, while exact specifications blur.},label={lst:qual}]
# Task 455 (True): "check whether the given month number contains 31 days or not"
# Qwen2.5 from 2-Worker Fusion (SmolLM2 + TinyLlama KV, 0 words):
def f0(v0):
    """returns the number of days in the month of February if the number is 2..."""
    if v0 == 2: return 28
    else: return 29

# Task 57 (True): "find the largest number that can be formed with the given list of digits"
# Qwen2.5 from SmolLM2 K=64 KV (0 words):
def f0(v0):
    """Given a list of integers, return the largest number that is divisible by all of them."""

# Task 230 (True): "replaces blank spaces in the string with the character"
# Qwen2.5 from 2-Worker Fusion (SmolLM2 + TinyLlama KV, 0 words):
def f0(v0, v1):
    """takes two strings and returns a new string with the first string replaced by the second."""
    return v0.replace(v0, v1)
\end{lstlisting}
\end{figure}

\subsection{Hybrid messages and harder benchmarks}
\label{sec:hybrid}
Feeding 16 copied words ($M=16$) before a scaled KV cache ($v=0.5$) improves \texttt{MBPP-8 Stripped} accuracy for all three senders, beats English-128 significantly on \texttt{SmolLM2}, and achieves significance at $p<10^{-6}$ compared to the copied words alone for 717 strictly untouched MBPP tasks.
However, in more challenging retrieval and generation tasks, it doesn't offer any significant performance advantage over the copied words alone.

\paragraph{Ordering, scaling, and late fusion.}
We first consider \texttt{SmolLM2} on \texttt{MBPP-8 Stripped} ($M=16$, $n=257$).
Having the $K=64$ cache preceding the copied words (\emph{KV-before-Words}, $v=1.0$) results in 78.21\%, which trails having only the copied words (\texttt{Surprisal-Only}, 81.32\%; $-3.11$\,pts, exact McNemar $p=0.29$).
Decreasing the scale factor for KV to $v=0.5$ increases \emph{KV-before-Words} to 82.10\% (77.82\% with $v=0.25$ and 80.54\% with $v=0.75$).
Reversing the order such that the copied words precede the cache (\emph{Words-Before-KV}) improves performance much more: 84.44\% at $v=1.0$ and 85.60\% [81.3, 89.9] at $v=0.5$ ($+4.28$\,pts, non-significant at $p=0.090$ relative to \texttt{Surprisal-Only}).
Since $v=0.5$ is a post-hoc choice based on the above numbers, it is not an independent hyperparameter in this case.

To see what happens when the two channels never interact through attention, we also ran a late fusion of their z-scored NLLs, with the KV weight chosen by 2-fold cross-validation.
The results were 74.71\% at $M=8$ ($+14.79$ points over \texttt{Surprisal-Only}, $p<0.0001$), 80.54\% at $M=16$ ($-0.78$ points, $p=0.81$), and 87.16\% at $M=24$ ($+4.28$ points, $p=0.0010$).
As an aside, 64 words copied without any KV cache (\texttt{Surprisal-Only}, $M=64$) yield 87.55\%.
Selection based on surprisal performs better than TF-IDF, leading words (Lead), and random choice at $M=16$ (81.32\% vs.\ 70.43\%, 76.26\%, and 71.60\%), but not at $M=24$ (82.88\% vs.\ 79.38\%, 82.88\%, and 83.27\%), nor at $M=8$ (59.92\% vs.\ 57.59\%, 59.14\%, and 45.91\%).

We then repeated the same exact procedure ($v=0.5$, $M=16$) with \texttt{TinyLlama} and \texttt{OLMo-2} using their respective rotations without any extra translator training (see Table~\ref{tab:hybrid_stripped}).
Across \texttt{SmolLM2}, \texttt{TinyLlama}, and \texttt{OLMo-2}, compared to \texttt{Surprisal-Only}, \texttt{WBK} performs 4.28, 4.67, and 5.06 points higher ($p=0.090$, $0.088$, and $0.060$), and 12.06 to 16.34 points higher than \texttt{Shuf-WBK}.
None of these three gains over \texttt{Surprisal-Only} is statistically significant on its own, although all point the same way.
We should keep in mind a couple of limitations when analyzing the above figures.
Firstly, since \texttt{Shuf-WBK} is 7--12 points worse than \texttt{Surprisal-Only}, the difference between \texttt{WBK} and \texttt{Shuf-WBK} measures the effect of wrong vs.\ correct cache simultaneously.
Secondly, because \texttt{Surprisal-Only} itself is 3.9 to 15.6 points higher than each sender's \texttt{Eng-128} from Table~\ref{tab:mbpp} (unpaired), the copied words themselves account for most of the gain over English.

\begin{table}[t]
\centering
\small
\caption{Cross-family \emph{Words-Before-KV} ($v=0.5$, $M=16$, $K=64$, no additional translator training) on \texttt{MBPP-8 Stripped} ($n=257$, Verbatim ceiling 92.61\%). \texttt{Shuf-WBK} permutes KV caches across the 8 candidates while keeping copied words aligned. \texttt{TinyLlama} and \texttt{OLMo-2} Procrustes rotations were refitted on 3,200 unlabeled texts here (vs.\ 4,000 in Table~\ref{tab:mbpp}, which gave 55.64\% and 63.42\% \texttt{Pure KV}).}
\label{tab:hybrid_stripped}
\resizebox{\linewidth}{!}{%
\begin{tabular}{lcccccc}
\toprule
Worker Family $\to$ \texttt{Qwen2.5} & \texttt{Eng-128} & \texttt{Pure KV} & \texttt{Surp-Only} & \texttt{Shuf-WBK} & \texttt{WBK} ($v=0.5$) & $\Delta$ vs.\ \texttt{Surp} ($p$) \\
\midrule
\texttt{SmolLM2-1.7B} (Anchor) & 77.43\% & 70.82\% & 81.32\% & 69.26\% & 85.60\% [81.3, 89.9] & $+4.28$ (0.090) \\
\texttt{TinyLlama-1.1B} (Procrustes) & 64.20\% & 53.31\% & 79.77\% & 68.48\% & 84.44\% [79.8, 88.7] & $+4.67$ (0.088) \\
\texttt{OLMo-2-1B} (Procrustes) & 63.81\% & 60.70\% & 78.60\% & 71.60\% & 83.66\% [79.4, 88.0] & $+5.06$ (0.060) \\
\bottomrule
\end{tabular}}
\end{table}

\paragraph{Untouched replication, paired English tests, and matched timing.}
Since $v=0.5$ was chosen on the 257-problem sanitized split and the individual family gains relative to \texttt{Surprisal-Only} were marginal ($p=0.060$ to $0.090$), we performed a series of follow-up tests on \texttt{SmolLM2}$\to$\texttt{Qwen2.5} with $v=0.5$ pre-set.
To test the generalization of the KV gain to an out-of-sample setting, we created 8-way stripped routing tasks using the full 974-problem MBPP corpus without any of the 257 sanitized test IDs, resulting in $n=717$ purely untouched problems.
On these untouched problems, \texttt{Pure KV} achieves 67.78\%, \texttt{Surprisal-Only} ($M=16$) achieves 69.74\%, \texttt{Shuf-WBK} achieves 62.20\%, while \texttt{WBK} ($v=0.5$) achieves 82.85\% [80.2, 85.6] --- a gain of $+13.11$ points [9.9, 16.2] over \texttt{Surprisal-Only} (exact McNemar $p<10^{-6}$) and $+15.06$ points over \texttt{Pure KV}.
Across the full $n=974$ MBPP dataset, \texttt{WBK} achieves 84.29\% [81.9, 86.6] against 73.92\% for \texttt{Surprisal-Only} ($+10.37$ points [7.6, 13.1], $p<10^{-6}$), 68.38\% for \texttt{Pure KV}, and 60.57\% for \texttt{Shuf-WBK}.

{\sloppy
In order to have exact paired comparisons against English in the $n=257$ sanitized splits, we created new \texttt{SmolLM2} \texttt{Eng-128} summaries and assessed \texttt{Pure KV}, \texttt{Surprisal-Only}, and \texttt{WBK} via the same document-level likelihood coordinator.
In \texttt{MBPP-8 Stripped}, \texttt{Eng-128} obtains 77.04\% (63.8 tokens on average), \texttt{Pure KV} obtains 70.82\% ($-6.23$ points from \texttt{Eng-128}, $p=0.097$), \texttt{Surprisal-Only} obtains 81.32\% ($+4.28$ points, $p=0.215$), and \texttt{WBK} ($v=0.5$) obtains 85.60\% ($+8.56$ points, $p=0.0062$), with only the latter obtaining a statistically significant improvement over English.
In \texttt{MBPP-8 Standard}, \texttt{Eng-128} obtains 97.67\% (56.7 tokens on average), while \texttt{Pure KV} obtains 94.55\% ($-3.11$ points, $p=0.057$), \texttt{Surprisal-Only} obtains 98.83\% ($+1.17$ points, $p=0.375$), and \texttt{WBK} obtains 98.44\% ($+0.78$ points, $p=0.727$).
\par}

{\sloppy
We similarly time-tested \texttt{Pure KV}, \texttt{WBK} ($v=0.5$, $M=16$), and \texttt{Eng-128}, side-by-side, using the identical per-document likelihood coordinator with warm 8-worker A100 batches ($n=25$ for KV/WBK, $n=10$ for \texttt{Eng-128}).
On the \texttt{MBPP-8 Standard} testbed, \texttt{Pure KV} runs in 172.6\,ms ($16.6\times$) while \texttt{WBK} runs in 211.2\,ms ($13.6\times$), against 2,865.4\,ms for \texttt{Eng-128}.
On the \texttt{MBPP-8 Stripped} testbed, \texttt{Pure KV} runs in 166.7\,ms ($19.4\times$) while \texttt{WBK} runs in 203.2\,ms ($15.9\times$), against 3,231.0\,ms for \texttt{Eng-128}.
\par}

\paragraph{Harder benchmarks and residual fine-tuning.}
We next evaluate four more difficult settings (Table~\ref{tab:boundary}).
In the case of \texttt{HotpotQA-10Doc} ($n=200$), we use the original articles and also an adapted version, where the \texttt{"Title: "} prefix is removed from the start of each article.
The maximum length of the generated sequence for full sanitized \texttt{MBPP} code generation task ($n=257$, \texttt{def f0(...)} stripped, $M=16$) is 96 new tokens.
For the \texttt{HumanEval}~\citep{chen2021humaneval} ($n=164$, $M=24$, up to 160 new tokens), we renamed the entry function to \texttt{f0}, leaving all other parts (parameter names, type annotations, etc.) unchanged.
For the \texttt{GSM8K}~\citep{cobbe2021gsm8k} (first 200 test questions, $M=16$, up to 192 new tokens), we score exact match on the normalized number.
Finally, we fine-tuned \texttt{CrossFamilyKVTranslator} directly in \emph{Words-Before-KV} mode on the unlabeled Python and WikiText datasets for 800 steps (batch size 8, learning rate $2\times 10^{-4}$), starting with $v_{\text{scale}}$ halved.
During fine-tuning, 80\% of samples used $M \in \{8, 16, 24\}$ and 20\% had no word channel at all.
We call this version the residual checkpoint.

\begin{table}[t]
\centering
\small
\caption{Boundary evaluations on \texttt{SmolLM2}$\to$\texttt{Qwen2.5} ($K=64$). Top block uses the pretrained checkpoint with fixed $v=0.5$ (no additional training); bottom block uses the 800-step residual-trained checkpoint (five rows). Dashes denote conditions not run under the matched protocol. The batched residual \texttt{MBPP} decoder uses a slightly different early-stop cadence than the unbatched zero-training decoder, shifting \texttt{Surp-Only} from 12.06\% to 13.23\%.}
\label{tab:boundary}
\resizebox{\linewidth}{!}{%
\begin{tabular}{llcccccc}
\toprule
Benchmark & Metric & $M$ & \texttt{Pure KV} & \texttt{Surp-Only} & \texttt{Shuf-WBK} & \texttt{WBK} & Verbatim \\
\midrule
\multicolumn{8}{l}{\textit{Pretrained checkpoint (no additional training, fixed $v=0.5$)}} \\
\texttt{HotpotQA-10Doc} ($n=200$) & Hit@1 & 16 & 46.50\% & 80.00\% & --- & 81.00\% & 91.50\% \\
\texttt{MBPP} Code Gen ($n=257$) & \texttt{pass@1} & 16 & --- & 12.06\% & 21.79\% & 24.12\% & --- \\
\midrule
\multicolumn{8}{l}{\textit{Residual-trained checkpoint (800 steps in Words-Before-KV mode)}} \\
\texttt{MBPP-8 Stripped} ($n=257$) & Acc & 16 & 68.48\% & 81.32\% & 47.08\% & 83.27\% & 92.61\% \\
\texttt{Title-Stripped HotpotQA} ($n=200$) & Hit@1 & 16 & 43.00\% & 81.50\% & 66.00\% & 77.00\% & --- \\
\texttt{MBPP} Code Gen ($n=257$) & \texttt{pass@1} & 16 & 1.95\% & 13.23\% & 10.51\% & 12.06\% & --- \\
\texttt{HumanEval} Stripped ($n=164$) & \texttt{pass@1} & 24 & 0.61\% & 17.07\% & 6.10\% & 4.88\% & 28.05\% \\
\texttt{GSM8K} Math ($n=200$) & EM & 16 & 1.50\% & 5.00\% & 1.50\% & 3.50\% & 22.00\% \\
\bottomrule
\end{tabular}}
\end{table}

For the default \texttt{HotpotQA-10Doc}, simply copying words surpasses all the hybrids.
\texttt{Lead-16} has a Hit@1 score of 83.00\% and \texttt{Lead-24} achieves 87.00\%, the latter above \texttt{Eng-128} (85.50\%).
\texttt{Surprisal-Only} ($M=16$) gets 80.00\%, \emph{Words-Before-KV} ($v=0.5$) gets 81.00\%, and \emph{KV-before-Words} ($v=0.25$) gets 81.50\%.
Late fusion does not contribute to the performance of \texttt{Surprisal-Only}, neither for $M=16$ nor $M=24$ ($+0.00$\,pts, $p=1.00$; cross-validated weights $[0, 0]$ for $M=16$ and $[0.1, 0.5]$ for $M=24$).
With the title prefix stripped, \texttt{Lead-16} is at 84.00\%, still beating \texttt{Surprisal-Only} (81.50\%) and \texttt{WBK} from the residual checkpoint (77.00\%, $p=0.175$).

For complete \texttt{MBPP} code generation ($n=257$, $M=16$), \texttt{WBK} without any further training ($v=0.5$) results in an improvement from 12.06\% (\texttt{Surprisal-Only}) to 24.12\% ($p=0.0001$), whereas for $v=1.0$, the number decreases to 8.56\%.
Most of this improvement is due to something else besides the document itself: \texttt{Shuf-WBK} ($v=0.5$), providing a cache from another \texttt{MBPP} task, achieves 21.79\%.
The difference between a correct cache and an incorrect one amounts to just $+2.33$ points ($p=0.345$), so most of the lift comes from having some code-task cache present.

{\sloppy
Fine-tuning lowered the validation loss, but downstream performance got worse.
During these 800 iterations, out-of-sample \texttt{WBK} continuation negative log likelihood went from 2.583 to 2.321, surpassing by $0.460$\,nats the words-only baseline (\texttt{WordsOnly}) and by $0.944$\,nats the shuffled cache (\texttt{Shuffled}).
Still, on the metrics in Table~\ref{tab:boundary}, \texttt{MBPP-8 Stripped} decreased from 85.60\% to 83.27\% (with \texttt{Shuf-WBK} dropping to 47.08\%), and \texttt{MBPP} generation fell from 24.12\% down to 12.06\%, just $+1.56$ points above \texttt{Shuf-WBK} ($p=0.60$).
On \texttt{HumanEval}, the residual \texttt{WBK} underperformed the copied words-only baseline by a wide margin (4.88\% vs.\ 17.07\%, $p<0.0001$), whereas on \texttt{GSM8K}, the difference was not distinguishable from noise ($p=0.58$).
Based on the residual checkpoint, \texttt{Pure KV} can solve hardly anything on \texttt{HumanEval} (0.61\%) or \texttt{GSM8K} (1.50\%) even compared to the modest verbatim ceilings of \texttt{Qwen2.5-1.5B} (28.05\% and 22.00\%).
\par}

\section{Related Work}
\label{sec:related}
\paragraph{Latent communication between agents.}
Several lines of work replace the text messages between LLMs with internal states.
CIPHER sends expected output embeddings instead of sampled tokens~\citep{pham2024cipher}, \citet{ramesh2025activations} merge intermediate activations, and LatentMAS and Interlat pass last-layer hidden states~\citep{zou2026latentmas,du2026interlat}.
A second group shares KV caches.
DroidSpeak reuses caches between models with the same architecture~\citep{liu2024droidspeak}, KVComm sends the KV pairs of selected layers~\citep{shi2026kvcomm}, KVCOMM reuses caches across agents whose prompts differ~\citep{ye2025kvcomm}, and C2C learns to project one model's cache into another's~\citep{fu2025c2c}.
\citet{liu2026beyondtokens} surveys this area.

\paragraph{KV-cache transfer across model families.}
Closest to our work are recent methods that map a sender's KV cache into the cache space of a receiver from a different family, so that the receiver can reuse the sender's context without reading it again.
Swarm Telepathy~\citep{alabdulkareem2026swat} and Mixture-of-Translators~\citep{lee2026mot} train the mapping with gradients, as does the dense latent communication of \citet{chen2026dense}, which is evaluated mostly within one family.
\citet{heo2026closedform} fit a closed-form ridge map per attention head for models within one family, KVPort extends that to different families and tokenizers~\citep{chu2026kvport}, and HeteroFold starts from a Procrustes-based closed-form map and then calibrates it with gradients~\citep{yun2026heterofold}.
Our setting differs in two ways.
We send a fixed-size message of 64 pooled slots, not a token-aligned cache.
And we add a sender by rotating its hidden states into the anchor sender's space, so the single trained translator is reused and nothing new is fitted on the receiver's side.
We work at a smaller scale (1B--1.7B models) and on a narrower set of tasks than these papers, and we did not run their methods, so we make no claim about how the approaches compare.

\paragraph{Do latent messages carry the content?}
Our shuffled-cache controls follow the same logic as recent audits that replace a latent message with one from a different example~\citep{zhang2026audit,cheng2026pay}.
\citet{cheng2026pay} conclude that a large effect from a cache need not come from it being the matching cache, which is what we see on \texttt{MBPP} generation.
LatentCommBench reports that, on average, none of the latent methods it tests beats its text or single-model baselines~\citep{tao2026latentcommbench}.
Our negative results on retrieval and generation are in line with that.

\paragraph{Hybrid messages and word selection.}
HyLaT also combines a latent channel with short text, using trained LoRA adapters on a shared backbone~\citep{mou2026hylat}; \emph{Words-Before-KV} needs no training and copies its words from the input.
Keeping the parts of a text that a language model finds most informative is the idea behind Selective Context~\citep{li2023selective} and LLMLingua~\citep{jiang2023llmlingua}; we apply it at the level of whole words, using the worker's own probabilities.
Compressing a context into a small number of slots that a language model can read has been studied as gist tokens, AutoCompressors, and ICAE~\citep{mu2023gist,chevalier2023autocompressors,ge2024icae}.

\paragraph{Aligning representations across models.}
Besides the Platonic Representation Hypothesis and Plato's Key, relative representations~\citep{moschella2023relative} and unsupervised embedding translation~\citep{jha2025universal} also rely on geometry shared across models, and \citet{achara2026multiway} use generalized Procrustes analysis to align three or more models in one space.
\citet{murphy2026jacobian} find that a rotation recovers most of what an unconstrained linear map achieves between language models, with ridge regression keeping a modest edge in some settings.
Our own mixed result, where the rotation wins for \texttt{OLMo-2} and Ridge is slightly ahead for \texttt{TinyLlama}, fits that picture.

\section{Discussion and Limitations}
\label{sec:limits}
\paragraph{Bandwidth.}
KV handoff trades message size for speed.
Removing the workers' autoregressive decoding cuts wall-clock time by 16.6 to 19.4$\times$ for \texttt{Pure KV} and 13.6 to 15.9$\times$ for \emph{Words-Before-KV} in our protocol-matched \texttt{SmolLM2}$\to$\texttt{Qwen2.5} experiments (Section~\ref{sec:hybrid}), but each cache takes $1.75\text{\,MiB}$ in \texttt{bfloat16} ($3.50\text{\,MiB}$ if two workers are fused together), while the English summaries of \texttt{MBPP-8 Stripped} created by \texttt{SmolLM2} average 358 bytes (about $5{,}100\times$ smaller).
Network transfer was not measured directly; that payload is small overhead within one cluster but would hurt over WANs.

\paragraph{Gist and exact text.}
After roughly 17 minutes of pretraining on around 32k general pairs, our 18.5M-parameter translator retains the gist of a document but not its precise details.
This is sufficient for coarse semantic tasks, such as getting close to English on cross-family code routing and getting a modest boost from two-worker fusion, but not for tasks where precision is required, such as identifier-stripped routing, Wikipedia-based information retrieval (\texttt{HotpotQA}), and multi-step generation (\texttt{MBPP}, \texttt{HumanEval}, \texttt{GSM8K}).
Placing 16 copied words before a scaled KV cache ($v=0.5$) outperforms \texttt{Eng-128} by $+8.56$\,pts ($p=0.0062$ on \texttt{SmolLM2}) on \texttt{MBPP-8 Stripped} and beats 16 copied words alone by $+13.11$\,pts ($p<10^{-6}$) on 717 untouched MBPP problems with $v=0.5$ fixed beforehand.
Nevertheless, the KV cache yields no statistically significant advantage over copied words alone on \texttt{HotpotQA}, \texttt{MBPP} generation, \texttt{HumanEval}, or \texttt{GSM8K}, while residual fine-tuning degrades generation.
Whether larger pretraining corpora, per-token KV entries in place of fixed-$K$ mean-pooling, norm constraints during hybrid training, or scaling up to 7B--70B models (where the Platonic Representation Hypothesis~\citep{huh2024platonic} suggests closer alignment between families) can overcome these limits is an open question.

\paragraph{Scope and timing.}
All models considered in our analysis have parameters in the range of 1B--1.7B, with one frozen receiver (\texttt{Qwen2.5-1.5B}) and three senders with a common hidden width of $d=2048$; our orthogonal rotation needs senders to have the same hidden width.
The KV latencies in Table~\ref{tab:scaling} (126.8--200.7\,ms) come from the slot-scaling runs, while the \texttt{Eng-128} latency and all speedups we quote come from the protocol-matched timing in Section~\ref{sec:hybrid}. An earlier \texttt{Eng-128} measurement of 4,060.4\,ms used a different coordinator pass, and we no longer rely on it. Under the protocol-matched timing, the \texttt{SmolLM2}$\to$\texttt{Qwen2.5} speedup is 16.6--19.4$\times$ for \texttt{Pure KV} and 13.6--15.9$\times$ for \texttt{WBK}, but we still did not time the mixed-family swarms separately.
We note also that all of our routing results are based on document-level likelihood evaluation (a joint multiple-choice prompt for KV caches did not beat chance), and we did not conduct an ablation on RoPE alignment.

\section{Conclusion}
Frozen LLMs from four different families can convey useful information via a shared 28-layer, 64-slot RoPE-aligned KV cache without producing any text, and adding another sender of identical width requires just a single closed-form rotation per layer.
On standard code routing, a mixed swarm of rotated senders remains close to English summaries, and inserting 16 copied words before a half-scaled KV cache moves all three senders past their English baselines under identifier-stripped routing without further training.
Outside of routing, the limits are clear: on \texttt{HotpotQA}, \texttt{MBPP} code generation, \texttt{HumanEval}, and \texttt{GSM8K}, the shared 64-slot KV cache provides no significant benefit over a few copied words, and residual fine-tuning hurts generation performance.
For now, cross-family KV transfers appear to be more suitable for semantic routing and as a complement to the copied words, while exact multi-step tasks will likely need richer or less compressed messages.

\bibliographystyle{plainnat}
\bibliography{references}

\end{document}